\documentclass[letterpaper]{article}
\PassOptionsToPackage{table}{xcolor}
\usepackage[preprint]{aaai2027}
\usepackage[hyphens]{url}  %
\usepackage{natbib}  %
\usepackage{caption} %
\usepackage[T1]{fontenc}
\usepackage[utf8]{inputenc}
\usepackage{amsmath,amssymb}
\usepackage{graphicx}
\usepackage{multirow}
\usepackage{colortbl}
\definecolor{headergray}{RGB}{185,185,195}
\usepackage[caption=false,font=footnotesize]{subfig}

\definecolor{headgray}{gray}{0.85}
\definecolor{rowgray}{gray}{0.95}
\usepackage{pifont}
\usepackage{bm}
\usepackage{enumitem}
\usepackage{adjustbox}
\usepackage{makecell}
\usepackage{tabularx}
\usepackage{array}
\usepackage{amsthm}

\newcommand{\circlefir}{\ding{182}}%
\newcommand{\circlesec}{\ding{183}}%
\newcommand{\circlethi}{\ding{184}}%
\usepackage{booktabs}
\def\method{\texttt{VIOLIN}}

\title{VIOLIN: Variational Perturbation Exploration with Latent Diffusion for Graph Out-of-Distribution Detection}
\author {
    Chenyu Wang\textsuperscript{\rm 1}\equalcontrib,
    Xuanting Fan\textsuperscript{\rm 2}\equalcontrib,
    Qi Zhang\textsuperscript{\rm 3}\corresponding,
    Yifan Wang\textsuperscript{\rm 3}\corresponding,
    Xiao Luo\textsuperscript{\rm 4}
}
\affiliations {
    \textsuperscript{\rm 1}\,School of Advanced Interdisciplinary Sciences, University of Chinese Academy of Sciences, Beijing, China\\
    \textsuperscript{\rm 2}\,Electronic Information School, Wuhan University, Wuhan, China\\
    \textsuperscript{\rm 3}\,School of Artificial Intelligence and Data Science, University of International Business and Economics, Beijing, China\\
    \textsuperscript{\rm 4}\,University of Wisconsin--Madison, Madison, United States\\
    wangchenyu263@mails.ucas.ac.cn, fan\_01@foxmail.com, zhangqi@uibe.edu.cn, yifanwang@uibe.edu.cn,
    xluo275@wisc.edu
}

\begin{document}
\maketitle

\begin{abstract}
In this work, we study graph out-of-distribution (OOD) detection, which aims to detect test graphs that differ from the training distribution. Previous approaches typically learn graph representations via graph neural networks (GNNs) for producing OOD scores. Despite the progress, the performance of existing approaches remains unsatisfactory due to data scarcity of in-distribution (ID) graphs and information loss during compact representation learning. Towards this end, we propose a novel approach named \underline{V}ariat\underline{i}onal Perturbation Expl\underline{o}ration with \underline{L}atent D\underline{i}ffusio\underline{n} (\method{}) for graph OOD detection. The core of our \method{} is to jointly utilize latent diffusion and variational modeling to expand graph samples and explore their properties for more informative OOD detection.
In particular, our \method{} first introduces a structure-aware latent diffusion model that incorporates multi-scale neighborhood information into denoising for richer data expansion. In addition, we enhance cross-scale consistency in graph representations to ensure smooth data expansion against high-frequency noise. More importantly, we introduce a variational perturbation model to characterize stochasticity of graph semantics in embedding space, semantically complementing compact representations. Combining statistics and representations then yields informative OOD scores reflecting intrinsic semantics.
Extensive experiments on benchmark datasets demonstrate the effectiveness of \method{} against diverse baseline methods.
\end{abstract}

\section{Introduction}

Graph neural networks (GNNs) integrate node attributes with graph topology and have become powerful representation learning tools for molecular property prediction, protein analysis, social network analysis, and fraud detection ~\cite{kipf2016semi,velivckovic2017graph,xu2018powerful}. However, most existing models assume that training and test graphs follow the same distribution, whereas real-world graphs may exhibit unseen node attributes, connectivity patterns, substructure combinations, or semantic classes~\cite{chen2025decoupled}. Under such distribution shifts, GNNs may produce unreliable yet overconfident predictions, posing risks in safety-critical applications such as drug discovery, disease diagnosis, and risk management~\cite{gui2022good,cai2025ml}. This necessitates graph-level out-of-distribution (OOD) detection, which aims to detect graphs that drift from the training distribution~\cite{zhang2025runa}.
\begin{figure}[t]
    \centering

    \subfloat[w/o Latent Diffusion Model]{%
        \includegraphics[
            width=0.48\columnwidth,
        ]{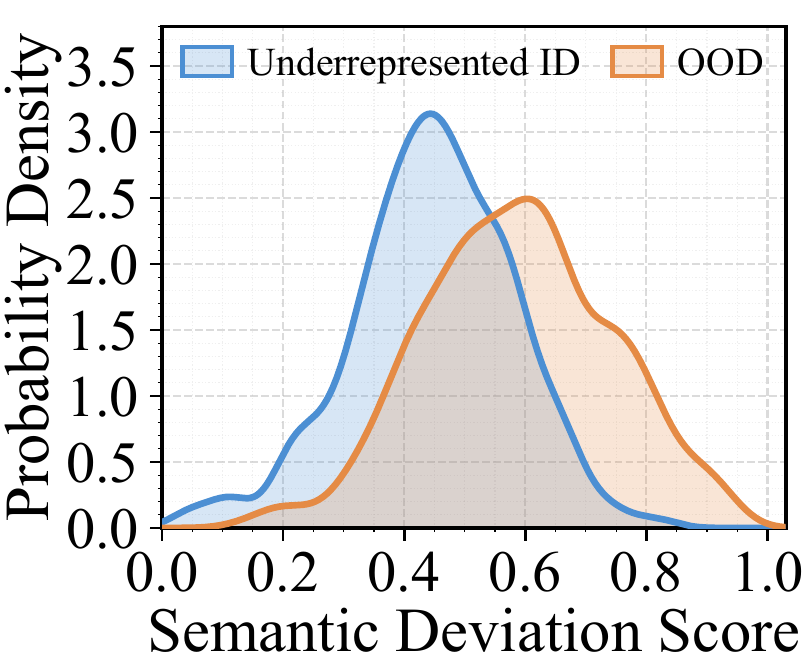}%
        \label{fig:motivation-a}%
    }%
    \hfill%
    \subfloat[w/ Latent Diffusion Model]{%
        \includegraphics[
            width=0.48\columnwidth,
        ]{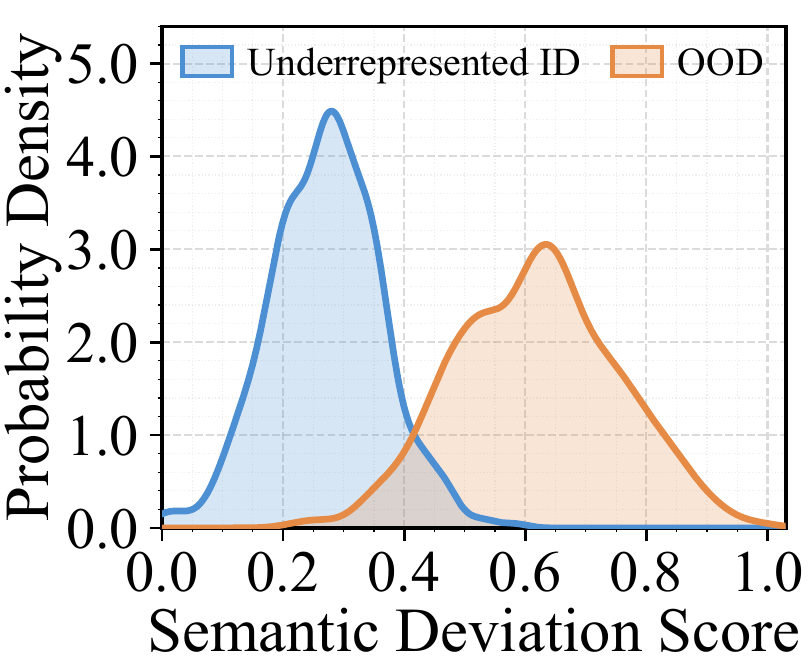}%
        \label{fig:motivation-b}%
    }%
    \vspace{-10pt}

    \subfloat[]{%
        \includegraphics[
            width=0.48\columnwidth,
        ]{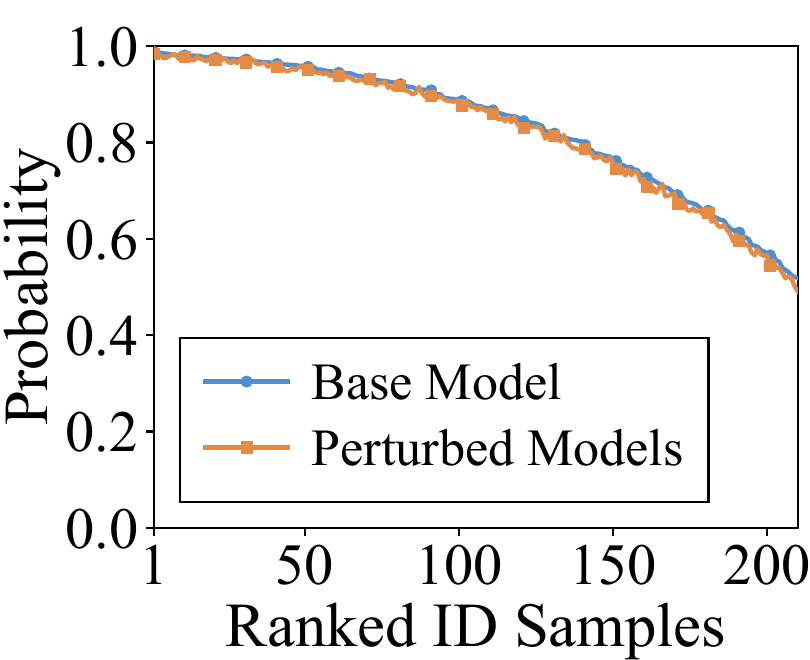}%
        \label{fig:motivation-c}%
    }%
    \hfill%
    \subfloat[]{%
        \includegraphics[
            width=0.48\columnwidth,
        ]{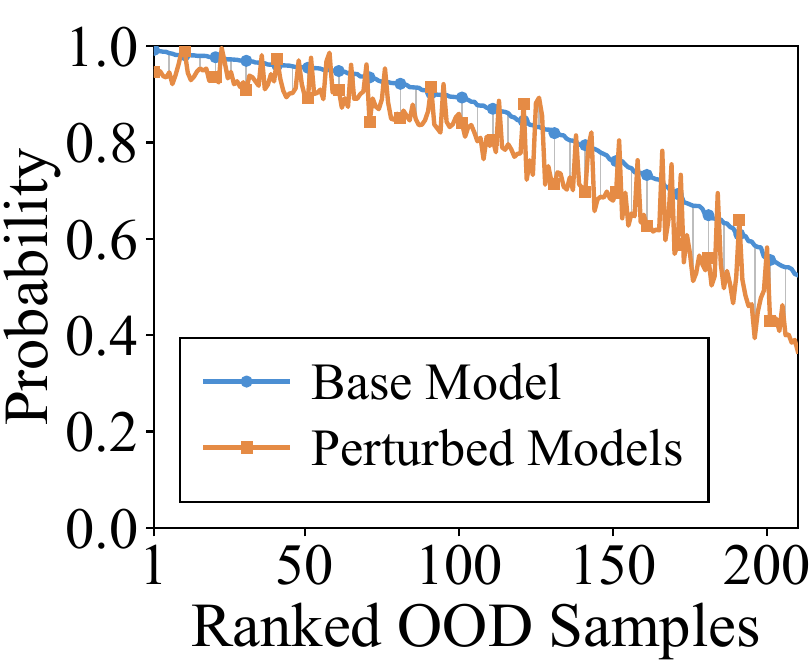}%
        \label{fig:motivation-d}%
    }%
    \vspace{-5pt}
    \caption{Motivating observations on BBBP and BACE datasets. (a) Underrepresented ID and OOD graphs exhibit substantial overlap in their semantic deviation score distributions, whereas (b) latent diffusion reduces this overlap and improves separation. (c) Weight perturbations cause only minor changes in ID predictions, while (d) OOD predictions deviate substantially from the base-model predictions.}
    \label{fig:motivation}
\end{figure}

Existing OOD detection methods mainly identify anomalous samples based on prediction confidence, feature distance, or energy scores \cite{liu2020energy}.
However, these generic scoring rules do not capture the structural and semantic patterns inherent in graph data. This limitation has motivated graph-aware detection methods~\cite{ding2026hgood}. GOOD-D \cite{liu2023good} performs node-level, graph-level, and group-level contrastive learning to capture multi-granularity patterns %
AGDiff \cite{cai2025leveraging} employs latent diffusion to generate near-normal pseudo-anomalous graph representations and jointly trains a classifier to learn more discriminative detection boundaries. Overall, existing methods improve OOD detection by learning structural patterns from observed ID graphs or constructing synthetic anomalies~\cite{sun2026learning}.
However, limited ID training graphs cannot cover plausible but unobserved semantic variations within each class, resulting in incomplete class-wise semantic regions \cite{dong2026sa}. Moreover, even when an OOD graph lies close to a learned ID region, its prediction may still lack stable and class evidence \cite{wang2025gold}.

Consequently, we attribute the difficulty of robust graph OOD detection to the following two important issues:
\circlefir{} \textbf{\textit{Limited coverage of plausible semantic variations within each ID class.}}
Graphs from the same class may differ in node attributes, local connectivity, and substructure combinations, whereas a limited training data capture only a subset of such variations. Consequently, underrepresented yet valid ID graphs may deviate from the observed class region and be misclassified as OOD. Figure~\ref{fig:motivation}(a) and (b) empirically highlights the importance of expanding the semantic coverage of each ID class to better distinguish underrepresented ID graphs from OOD graphs.
\circlesec{} \textbf{\textit{Insufficient assessment of prediction stability under model parameter perturbations.}}
Even with well-characterized class-wise semantic regions, some near-OOD graphs may mimic local patterns of known classes, thereby receiving high confidence and being mapped close to ID regions. However, unlike genuine ID predictions supported by class-consistent semantics, such predictions may rely on fragile local patterns and thus be more sensitive to parameter perturbations.
Figure~\ref{fig:motivation}(c) and (d) empirically support prediction variation under parameter perturbations as a complementary signal for identifying near-OOD graphs.

Towards this end, we propose \method, a graph-level OOD detection framework that jointly models semantic neighborhoods in data space and parameter neighborhoods in model space. The former expands plausible within-class ID variations, whereas the latter evaluates prediction stability across neighboring models.
During training, we perform latent diffusion conditioned on multi-hop neighborhoods in a continuous node space and employ multi-scale smoothing and label-aware contrastive learning to construct semantic regions with broader coverage and discriminative class-wise semantic prototypes. We then freeze the graph encoder and learn lightweight variational perturbations for the projection and classification heads. By aligning neighboring model responses on ID graphs, we construct a response prototype for each class from changes in the projected representations and predictions.
At inference, semantic prototype distance and perturbation response distance are normalized and fused to detect both semantically shifted OOD graphs and unstable OOD predictions near the ID regions.

To summarize, we provide a concise overview of the main contributions of this paper, which are outlined as follows:

\begin{itemize}[leftmargin=*]
    \item[\circlefir{}] \textbf{\textit{New Perspective:}} We present a perspective on graph OOD detection based on semantic support and prediction stability. ID graphs are expected to receive sufficient support from plausible variations of the same class and maintain stable predictions under reasonable parameter changes, whereas OOD graphs may violate either property.
    \item[\circlesec{}] \textbf{\textit{Novel Methodology:}} We propose \method{}, which combines latent diffusion conditioned on multi-hop neighborhoods with lightweight variational model perturbation to construct a more discriminative unified OOD score.
    \item[\circlethi{}] \textbf{\textit{Extensive Experiments:}} We conduct extensive experiments on public datasets, demonstrating the superiority of \method{} over existing methods.
\end{itemize}

\section{Related Work}

\subsection{Graph Diffusion Models}
Diffusion-based graph modeling has advanced from directly diffusing graph components to performing diffusion in compact latent spaces~\cite{kong2023autoregressive,fu2024hyperbolic,luo2024gala,zhang2026disco}.
GraphGDP~\cite{huang2022graphgdp} develops a permutation-invariant continuous-time diffusion process for graph generation.
EDGE~\cite{chen2023efficient} improves scalability through sparse edge-removal diffusion and explicit degree guidance.
However, diffusion over high-dimensional discrete node and edge variables remains computationally demanding and may struggle to capture multimodal graph distributions~\cite{he2025long}.
Therefore, Graphusion~\cite{yang2024graphusion} maps graphs into a topology-aware latent space and performs diffusion over the resulting latent representations.
LGD~\cite{zhou2024unifying} further unifies graph generation and prediction by formulating prediction tasks as conditional generation in latent space.
Despite their effectiveness, these methods mainly address graph generation or general prediction rather than explicitly characterizing ID semantic regions for OOD detection~\cite{zou2025provable,song2026breaking}.

\subsection{Model Perturbation for OOD Detection}
Model perturbation provides a direct way to assess prediction instability under distribution shifts~\cite{gong2026decent}.
Ovadia et al.~\cite{ovadia2019can} show that conventional uncertainty estimates can deteriorate as the test distribution deviates from the training distribution, motivating uncertainty estimation from model-space variations.
VMP~\cite{jing2022variational} further learns variational perturbations over pretrained model parameters with parameter sharing.
Recent studies have directly modified model parameters for OOD detection.
RankWeight~\cite{song2024rankfeat} removes the dominant rank-one component from a deep weight matrix and exploits the different prediction changes of ID and OOD samples.
PRO~\cite{chen2025leveraging} further demonstrates that perturbation sensitivity provides useful evidence for OOD detection.
However, these methods mainly target image data and rely on fixed or global parameter modifications, repeated weight sampling, or input perturbations~\cite{hou2026graph}.
They typically produce generic uncertainty estimates or global discrepancy measures, without explicitly modeling the stable perturbation responses exhibited by the samples of each ID class~\cite{yang2025bounded,tang2026cross,hofmann2026ap}.

\begin{figure*}[htbp]
    \centering
    \includegraphics[
        width=\textwidth,
    ]{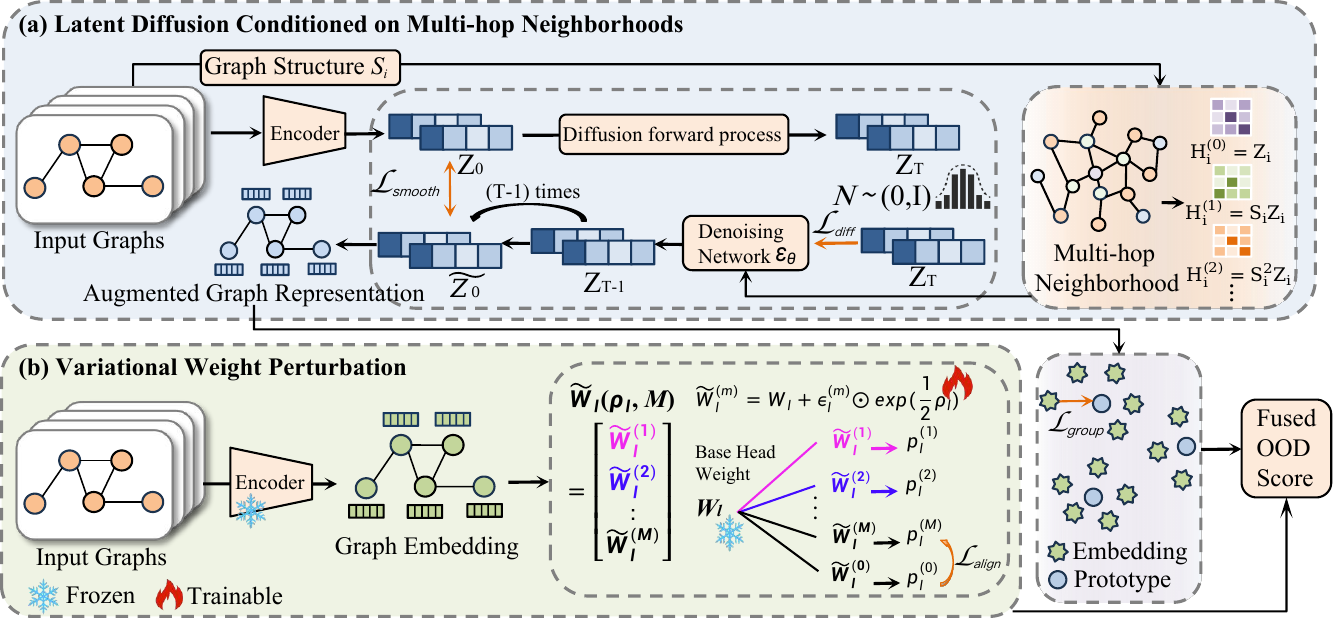}
    \vspace{-15pt}
    \caption{(a) A multi-hop neighborhood-conditioned latent diffusion model enhances graph representations and constructs class-wise semantic prototypes. (b) With the graph encoder frozen, learnable variational weight perturbations are applied to the prediction head to generate multiple predictions. The semantic and perturbation scores are fused for OOD detection.}
    \label{fig:framework}
    \vspace{-10pt}
\end{figure*}

\section{The Proposed \method{}}
In this section, we introduce \method{} for graph OOD detection. Figure~\ref{fig:framework} illustrates its overall architecture. The framework models ID graphs from both semantic and perturbation perspectives. In the semantic view, the graph encoder produces node latent representations, which are refined by a multi-hop neighborhood conditioned latent diffusion model with multi-scale alignment to suppress high frequency noise and ensure smooth expansion. The augmented representations are pooled into graph embeddings and used to form class-wise semantic prototypes, enabling prototype semantic scoring. In the perturbation view, the encoder is frozen and only the prediction head is perturbed through learnable variational weight perturbations. By comparing the original and perturbed representations and predictions, \method{} characterizes semantic stochasticity and estimates prediction stability under model perturbations. The final OOD score combines semantic prototype distance with perturbation response statistics as complementary evidence.

\subsection{Notations and Problem Statement}

\noindent\textbf{Notations.} Let $\mathcal{D}_{\mathrm{tr}}=\{(\mathcal{G}_i,y_i)\}_{i=1}^{N_{\mathrm{tr}}}$ denote the labeled ID training set, where $N_{\mathrm{tr}}$ is the number of training graphs and $y_i\in\mathcal{Y}_{\mathrm{in}}=\{1,\ldots,C\}$ is the label of $\mathcal{G}_i$ in the set of $C$ known classes. Each graph is represented as $\mathcal{G}_i=(\mathcal{V}_i,\mathcal{E}_i,\bm{X}_i,\bm{B}_i)$, where $\mathcal{V}_i$ and $\mathcal{E}_i$ are the node and edge sets, respectively, $\bm{X}_i\in\mathbb{R}^{n_i\times d_x}$ is the node feature matrix, $\bm{B}_i$ denotes optional edge attributes, and $n_i=|\mathcal{V}_i|$ is the number of nodes. Its adjacency matrix is denoted by $\bm{A}_i\in\{0,1\}^{n_i\times n_i}$. A shared graph encoder $f_{\theta}$ extracts the node latent matrix $\bm{H}_i=f_{\theta}(\bm{X}_i,\bm{A}_i,\bm{B}_i)$, where $\bm{H}_i\in\mathbb{R}^{n_i\times d_h}$. A permutation-invariant readout function first aggregates $\bm{H}_i$ into a graph-level representation. A projection head $g_{\phi}$ and a classification head $q_{\omega}$ then produce the semantic representation $\bm{z}_i=g_{\phi}(\operatorname{READOUT}(\bm{H}_i))$, the logit vector $\bm{\ell}_i=q_{\omega}(\bm{z}_i)$, and the class probability vector $\bm{p}_i=\operatorname{softmax}(\bm{\ell}_i)$. The normalized representation $\overline{\bm{z}}_i=\bm{z}_i/\|\bm{z}_i\|_2$ is used for contrastive learning and semantic prototype construction.

\noindent\textbf{Problem Statement.}
Given an in-distribution dataset
\(\mathcal{D}_{\mathrm{in}} = \{\mathcal{G}_1,\dots,\mathcal{G}_{N_1}\}\)
where graphs are sampled from a distribution \(P_{\mathrm{in}}\) over graphs,
and an out-of-distribution dataset
\(\mathcal{D}_{\mathrm{out}} = \{\mathcal{G}'_1,\dots,\mathcal{G}'_{N_2}\}\)
where graphs are sampled from an alternative distribution \(P_{\mathrm{out}}\) over graphs.
The target is to correctly discover the source distribution for each test graph \(\mathcal{G}\).
A scoring function \(S_{\mathrm{ood}}(\cdot)\) is trained only on labeled ID training data
and evaluated on disjoint ID and OOD test sets. Category labels are not used during evaluation.

\subsection{Structure-aware Latent Diffusion for Smooth Data Expansion}
To better capture underrepresented variations within each ID class, we introduce a structure-aware latent diffusion module that expands ID semantic regions. This module consists of a multi-hop neighborhood conditioned latent diffusion model and a multi-scale representation alignment objective.

\noindent\textbf{Structure-aware Latent Diffusion Model.}
To capture structural contexts at different neighborhood scales, we define the normalized propagation matrix as~\cite{marrium2026diffusion}:
\begin{equation}
    \bm{S}_i
    =
    \widetilde{\bm{D}}_i^{-1/2}
    \widetilde{\bm{A}}_i
    \widetilde{\bm{D}}_i^{-1/2},
\label{eq:normalized_propagation}
\end{equation}
in which $\widetilde{\bm{A}}_i=\bm{A}_i+\bm{I}_{n_i}$, $\bm{I}_{n_i}$ is the identity matrix, and $\widetilde{\bm{D}}_i$ is the degree matrix of $\widetilde{\bm{A}}_i$. The structural condition associated with neighborhood order $k$ is defined as
\begin{equation}
    \bm{C}_i^{(k)}
    =
    \Gamma_{\chi}
    \left(
    \bm{S}_i^{k}\bm{H}_i
    \right),
\label{eq:multihop_condition}
\end{equation}
where $\Gamma_{\chi}$ is the condition encoder and $k\in\mathcal{K}=\{0,1,2\}$ denotes the neighborhood order.
Taking the clean node latent matrix as the initial diffusion state, the forward diffusion process is:
\begin{equation}
    \bm{H}_{i,t}
    =
    \sqrt{\overline{\alpha}_t}\bm{H}_{i,0}
    +
    \sqrt{1-\overline{\alpha}_t}\bm{\epsilon},
\label{eq:forward_diffusion}
\end{equation}
where $\bm{H}_{i,0}=\bm{H}_i$, $t\in\{1,\ldots,T\}$ is the diffusion timestep, $T$ represents the total number of diffusion steps, $\alpha_t=1-\beta_t$, $\overline{\alpha}_t=\prod_{s=1}^{t}\alpha_s$, $\beta_t\in(0,1)$ is the noise variance, and $\bm{\epsilon}\in\mathbb{R}^{n_i\times d_h}$ is standard Gaussian noise.
A graph denoising network is trained to recover the injected noise under the corresponding structural condition:
\begin{equation}
\begin{aligned}
    \mathcal{L}_{\mathrm{diff}}
    =
    \mathbb{E}_{i,t,k,\bm{\epsilon}}
    \Big[
    \big\|
    \bm{\epsilon}
    -
    \bm{\epsilon}_{\xi}
    (
    \bm{H}_{i,t},
    t,
    \bm{A}_i,
    \bm{C}_i^{(k)}
    )
    \big\|_F^2
    \Big],
\end{aligned}
\label{eq:diffusion_loss}
\end{equation}
where $\bm{\epsilon}_{\xi}$ is the graph denoising network parameterized by $\xi$, $\|\cdot\|_F$ is the Frobenius norm, and the expectation is over $i$, $t$, $k$, and $\bm{\epsilon}$.
Based on the predicted noise, the clean node latent matrix is estimated by
\begin{equation}
\begin{aligned}
    \widetilde{\bm{H}}_{i,0}^{(k,t)}
    =
    \frac{
    \bm{H}_{i,t}
    -
    \sqrt{1-\overline{\alpha}_t}
    \bm{\epsilon}_{\xi}
    (
    \bm{H}_{i,t},
    t,
    \bm{A}_i,
    \bm{C}_i^{(k)}
    )
    }{
    \sqrt{\overline{\alpha}_t}
    }.
\end{aligned}
\label{eq:clean_latent_estimate}
\end{equation}

\noindent\textbf{Multi-scale Representation Alignment.}
Element-wise denoising alone cannot explicitly preserve neighborhood relationships across structural scales and may introduce local high-frequency distortions. We therefore impose a multi-scale smoothness objective to align the denoised representations with the original graph structure~\cite{zhu2025sdmg}:
\begin{equation}
\begin{aligned}
    \mathcal{L}_{\mathrm{mss}}
    =
    \mathbb{E}_{i,k,t,\bm{\epsilon}}
    \Bigg[
    \sum_{s=0}^{2}
    w_s
    \Big(
    1-
    \operatorname{cos}_F
    (
    \bm{S}_i^s\bm{H}_{i,0},
    \bm{S}_i^s\widetilde{\bm{H}}_{i,0}^{(k,t)}
    )
    \Big)
    \Bigg],
\end{aligned}
\label{eq:mss_loss}
\end{equation}
where $s\in\{0,1,2\}$ is the structural scale, $w_s\geq0$ is its weight, and $\operatorname{cos}_F(\cdot,\cdot)$ is the cosine similarity based on the Frobenius inner product.
During latent augmentation, a moderate diffusion timestep is used to partially corrupt the original node latent matrix:
\begin{equation}
    \bm{H}_{i,t_a}^{(r)}
    =
    \sqrt{\overline{\alpha}_{t_a}}\bm{H}_i
    +
    \sqrt{1-\overline{\alpha}_{t_a}}\bm{\epsilon}_i^{(r)},
\label{eq:partial_noising}
\end{equation}
where $t_a\in\{1,\ldots,T-1\}$ is the augmentation timestep, $r\in\{1,\ldots,R\}$ indexes the augmented views, $R$ is the number of views per neighborhood order, and $\bm{\epsilon}_i^{(r)}$ is independently sampled Gaussian noise.
The conditional reverse process generates an augmented node latent matrix according to
\begin{equation}
    \widehat{\bm{H}}_i^{(k,r)}
    \sim
    p_{\xi}
    \left(
    \bm{H}_{i,0}
    \mid
    \bm{H}_{i,t_a}^{(r)},
    \bm{A}_i,
    \bm{C}_i^{(k)}
    \right),
\label{eq:conditional_reverse}
\end{equation}
where $p_{\xi}$ is the reverse diffusion process induced by the denoising network.
Each augmented node latent matrix is mapped into the shared semantic space through
\begin{equation}
    \widehat{\bm{z}}_i^{(k,r)}
    =
    g_{\phi}
    \left(
    \operatorname{READOUT}
    \left(
    \widehat{\bm{H}}_i^{(k,r)}
    \right)
    \right).
\label{eq:augmented_representation}
\end{equation}
For each training minibatch, the normalized representations of all original and augmented views form a view set $\mathcal{U}$. The supervised contrastive loss is defined as
\begin{equation}
\begin{aligned}
    \mathcal{L}_{\mathrm{scl}}
    & =
    -\frac{1}{|\mathcal{U}|}
    \sum_{a\in\mathcal{U}}
    \frac{1}{|\mathcal{P}(a)|}
    \sum_{b\in\mathcal{P}(a)} \\
    &\quad {}\times \log
    \frac{
    \exp(\bm{v}_a^{\top}\bm{v}_b/\tau_{\mathrm{scl}})
    }{
    \sum\limits_{u\in\mathcal{U}\setminus\{a\}}
    \exp(\bm{v}_a^{\top}\bm{v}_u/\tau_{\mathrm{scl}})
    },
\end{aligned}
\label{eq:supervised_contrastive_loss}
\end{equation}
where $\bm{v}_a=\bm{z}_a/\|\bm{z}_a\|_2$ is the normalized representation of view $a$, $y_a$ is its label, $\mathcal{P}(a)=\{b\in\mathcal{U}\setminus\{a\}:y_b=y_a\}$ is its positive set, and $\tau_{\mathrm{scl}}>0$ is the contrastive temperature.
The overall objective for learning the latent semantic space is
\begin{equation}
\begin{aligned}
    \mathcal{L}_{\mathrm{latent}}
    ={}&
    \lambda_{\mathrm{diff}}\mathcal{L}_{\mathrm{diff}}
    +
    \lambda_{\mathrm{mss}}\mathcal{L}_{\mathrm{mss}}
    +
    \lambda_{\mathrm{scl}}\mathcal{L}_{\mathrm{scl}},
\end{aligned}
\label{eq:latent_total_loss}
\end{equation}
where $\mathcal{L}_{\mathrm{scl}}$ is the supervised contrastive loss, and all $\lambda$ terms are non-negative balancing coefficients.
After training, the normalized original and augmented views belonging to class $c$ form the semantic bank $\mathcal{Z}_c^{\mathrm{sem}}$. The bank is divided into $Q_c$ semantic clusters, and the prototype of the $q$-th cluster is defined as
\begin{equation}
    \bm{\mu}_{c,q}^{\mathrm{sem}}
    =
    \frac{
    \sum_{\bm{v}\in\mathcal{C}_{c,q}}\bm{v}
    }{
    \left\|
    \sum_{\bm{v}\in\mathcal{C}_{c,q}}\bm{v}
    \right\|_2
    },
\label{eq:semantic_prototype}
\end{equation}
where $\mathcal{C}_{c,q}\subseteq\mathcal{Z}_c^{\mathrm{sem}}$ is the $q$-th semantic cluster of class $c$ and $q\in\{1,\ldots,Q_c\}$.

\subsection{Variational Perturbation for Complementary Stochasticity Modeling}
Since semantic expansion alone always fails to capture model uncertainty, we introduce a variational perturbation model with the encoder frozen, extracting stochastic signatures from perturbed outputs to quantify model sensitivity.

\noindent\textbf{Variational Perturbation Model.}
Fixed Gaussian noise demands tedious tuning and yields uniform perturbations, where a poor choice either fails to separate ID from OOD or harms accuracy. We thus adopt a variational approach~\cite{jing2022variational} that learns adaptive per-layer magnitudes to balance discrimination and stability, and samples perturbations from the learned distribution for each instance. The weight matrix of the $m$-th sampled model is defined as:
\begin{equation}
    \bm{W}_l^{(m)}
    =
    \bm{W}_l
    +
    \bm{E}_l^{(m)}
    \odot
    \left[
    \exp
    \left(
    \frac{1}{2}\bm{\rho}_l
    \right)
    \bm{1}_{d_l^{\mathrm{in}}}^{\top}
    \right],
\label{eq:vmp_sampling}
\end{equation}
where $l$ indexes perturbed layers, $\bm{W}_l\in\mathbb{R}^{d_l^{\mathrm{out}}\times d_l^{\mathrm{in}}}$ is its frozen weight matrix, $m\in\{1,\ldots,M\}$ indexes models, $\bm{E}_l^{(m)}$ contains standard Gaussian noise, $\odot$ denotes element multiplication, $\bm{1}_{d_l^{\mathrm{in}}}$ is an all-ones vector, and $\bm{\rho}_l\in\mathbb{R}^{d_l^{\mathrm{out}}}$ contains learnable log-variances.
Let $\boldsymbol{\rho}=\{\bm{\rho}_l\}_l$ collect the perturbation parameters. The variational posterior is:
\begin{equation}
\begin{aligned}
    q_{\boldsymbol{\rho}}
    \left(
    \Delta\bm{W}
    \right)
    =
    \prod_l
    \prod_{j=1}^{d_l^{\mathrm{out}}}
    \mathcal{N}
    \left(
    \Delta\bm{W}_{l,j:};
    \bm{0},
    \sigma_{l,j}^{2}
    \bm{I}_{d_l^{\mathrm{in}}}
    \right),
\end{aligned}
\label{eq:vmp_posterior}
\end{equation}
where $\Delta\bm{W}_{l,j:}$ is the perturbation of the $j$-th row in layer $l$ and $\sigma_{l,j}^{2}=\exp(\rho_{l,j})$ is its posterior variance.
The variance of the adaptive Gaussian prior is defined as
\begin{equation}
    \tau_{l,j}^{2}
    =
    \lambda_{\mathrm{prior}}
    \operatorname{Var}
    \left(
    \bm{W}_{l,j:}
    \right)
    +
    \delta_{\mathrm{prior}},
\label{eq:vmp_prior_variance}
\end{equation}
where $\bm{W}_{l,j:}$ is the $j$-th row of $\bm{W}_l$, $\lambda_{\mathrm{prior}}>0$ controls the prior scale, and $\delta_{\mathrm{prior}}>0$ is a numerical stability constant.
For graph $\mathcal{G}_i$, the unperturbed model produces $(\bm{z}_i^{(0)},\bm{\ell}_i^{(0)},\bm{p}_i^{(0)})$, while the $m$-th perturbed model produces $(\bm{z}_i^{(m)},\bm{\ell}_i^{(m)},\bm{p}_i^{(m)})$. The normalized semantic representation of model $m$ is denoted by $\overline{\bm{z}}_i^{(m)}=\bm{z}_i^{(m)}/\|\bm{z}_i^{(m)}\|_2$.
Only the perturbation parameters $\boldsymbol{\rho}$ are optimized using
\begin{equation}
\begin{aligned}
    \mathcal{L}_{\mathrm{vmp}}
    ={}&
    \frac{1}{N_{\mathrm{tr}}M}
    \sum_{i=1}^{N_{\mathrm{tr}}}
    \sum_{m=1}^{M}
    \Big[
    -\log p_{i,y_i}^{(m)}
    \\
    &+
    \lambda_p
    \operatorname{JS}
    \left(
    \operatorname{sg}[\bm{p}_i^{(0)}],
    \bm{p}_i^{(m)}
    \right)
    \\
    &+
    \lambda_z
    \left(
    1-
    \operatorname{sg}
    [\overline{\bm{z}}_i^{(0)}]^{\top}
    \overline{\bm{z}}_i^{(m)}
    \right)
    \Big]
    \\
    &+
    \beta_{\mathrm{KL}}
    D_{\mathrm{KL}}
    \left(
    q_{\boldsymbol{\rho}}
    \Vert
    p_{\mathrm{prior}}
    \right),
\end{aligned}
\label{eq:vmp_objective}
\end{equation}
where $p_{i,y_i}^{(m)}$ is the probability assigned to the ground-truth class, $\operatorname{JS}(\cdot,\cdot)$ is the Jensen--Shannon divergence, $\operatorname{sg}[\cdot]$ is the stop-gradient operator, and $\lambda_p$, $\lambda_z$, and $\beta_{\mathrm{KL}}$ are non-negative balancing coefficients.

\noindent\textbf{Complementary Stochastic Properties.}
With the learned perturbation distribution, we summarize the sampled outputs to characterize semantic and predictive stochasticity. The mean perturbed logit vector is defined as
\begin{equation}
    \overline{\bm{\ell}}_i
    =
    \frac{1}{M}
    \sum_{m=1}^{M}
    \bm{\ell}_i^{(m)}.
\label{eq:mean_perturbed_logit}
\end{equation}
The predicted class of model $m$ is
\begin{equation}
    \widehat{y}_i^{(m)}
    =
    \arg\max_{c\in\mathcal{Y}_{\mathrm{in}}}
    p_{i,c}^{(m)},
\label{eq:perturbed_prediction}
\end{equation}
where $m=0$ denotes the unperturbed model and $m\in\{1,\ldots,M\}$ indexes the perturbed models.
The raw response vector $r_{i}^{raw}$ can be defined as follows:
\begin{equation}
    \bm{r}_i^{\mathrm{raw}}
    =
    \left[
    r_{i,\mathrm{prob}},
    r_{i,\mathrm{logit}},
    r_{i,\mathrm{repr}},
    r_{i,\mathrm{flip}}
    \right]^{\top},
\label{eq:raw_response_vector}
\end{equation}
where \( r_{i,\mathrm{prob}} = \frac{1}{M}\sum_{m=1}^{M} \operatorname{JS}(\bm{p}_i^{(0)}, \bm{p}_i^{(m)}) \) is the probability disagreement statistic, \( r_{i,\mathrm{logit}} = \frac{1}{MC}\sum_{m=1}^{M} \|\boldsymbol{\ell}_i^{(m)} - \overline{\boldsymbol{\ell}}_i\|_2^2 \) is the logit dispersion statistic, \( r_{i,\mathrm{repr}} = \frac{1}{M}\sum_{m=1}^{M} (1 - (\overline{\bm{z}}_i^{(0)})^{\top} \overline{\bm{z}}_i^{(m)}) \) is the representation deviation statistic, \( r_{i,\mathrm{flip}} = \frac{1}{M}\sum_{m=1}^{M} \mathbb{I}[\widehat{y}_i^{(m)} \neq \widehat{y}_i^{(0)}] \) is the prediction-flip statistic, \( \mathbb{I}[\cdot] \) is the indicator function and \( C \) is the number of known classes.
Component-wise standardization over the ID training set then gives
\begin{equation}
    \bm{r}_i
    =
    \left(
    \bm{r}_i^{\mathrm{raw}}
    -
    \bm{\mu}^{\mathrm{raw}}
    \right)
    \oslash
    \left(
    \bm{\sigma}^{\mathrm{raw}}
    +
    \delta_{\mathrm{std}}\bm{1}_4
    \right),
\label{eq:response_standardization}
\end{equation}
where $\bm{\mu}^{\mathrm{raw}}$ and $\bm{\sigma}^{\mathrm{raw}}$ are the component-wise mean and standard deviation of the raw training responses, $\oslash$ denotes component-wise division, $\bm{1}_4$ is the four-dimensional all-one vector, and $\delta_{\mathrm{std}}>0$ is a numerical stability constant.
For class $c$, the standardized responses form the class response set $\mathcal{R}_c=\{\bm{r}_i:y_i=c\}$.
The corresponding component-wise variance is defined as follows:
\begin{equation}
    \bm{\nu}_c^{\mathrm{rsp}}
    =
    \frac{1}{N_c}
    \sum_{i:y_i=c}
    \left(
    \bm{r}_i-\bm{\mu}_c^{\mathrm{rsp}}
    \right)
    \odot
    \left(
    \bm{r}_i-\bm{\mu}_c^{\mathrm{rsp}}
    \right),
    \label{eq:class_response_variance}
\end{equation}
where $\bm{\mu}_c^{\mathrm{rsp}} = \frac{1}{N_c} \sum_{i:y_i=c} \bm{r}_i$ is the component-wise mean, and $N_c$ is the number of ID training graphs in class $c$.

\subsection{Overall Optimization and OOD Scoring}
\label{subsec:dual_ood}

Given an unlabeled test graph $\mathcal{G}_{*}$, the frozen base model produces the node latent matrix $\bm{H}_{*}$, semantic representation $\bm{z}_{*}^{(0)}$, logit vector $\bm{\ell}_{*}^{(0)}$, and probability vector $\bm{p}_{*}^{(0)}$. Its normalized semantic representation is $\overline{\bm{z}}_{*}^{(0)}=\bm{z}_{*}^{(0)}/\|\bm{z}_{*}^{(0)}\|_2$, and its base predicted class is $\widehat{c}_{*}=\arg\max_{c\in\mathcal{Y}_{\mathrm{in}}}p_{*,c}^{(0)}$.
The semantic branch compares the normalized test representation with all class-wise semantic prototypes:
\begin{equation}
\begin{aligned}
    s_{\mathrm{sem}}
    \left(
    \mathcal{G}_{*}
    \right)
    =
    \min_{\substack{
    c\in\mathcal{Y}_{\mathrm{in}}\\
    1\leq q\leq Q_c
    }}
    \left[
    1-
    (\overline{\bm{z}}_{*}^{(0)})^{\top}
    \bm{\mu}_{c,q}^{\mathrm{sem}}
    \right].
\end{aligned}
\label{eq:semantic_score}
\end{equation}
In parallel, the test graph is evaluated by the $M$ perturbed models. Its resulting raw response vector is standardized using the training statistics in Equation~\eqref{eq:response_standardization}, producing $\bm{r}_{*}\in\mathbb{R}^{4}$.
Conditioned on the base predicted class $\widehat{c}_{*}$, the response anomaly score is
\begin{equation}
\begin{aligned}
    s_{\mathrm{rsp}}
    \left(
    \mathcal{G}_{*}
    \right)
    =
    \left[
    \sum_{u=1}^{4}
    \frac{
    (r_{*,u}
    -
    \mu_{\widehat{c}_{*},u}^{\mathrm{rsp}})^2
    }{
    \nu_{\widehat{c}_{*},u}^{\mathrm{rsp}}
    +
    \delta_{\mathrm{rsp}}
    }
    \right]^{1/2},
\end{aligned}
\label{eq:response_score}
\end{equation}
where $u\in\{1,\ldots,4\}$ indexes the response components and $\delta_{\mathrm{rsp}}>0$ is a numerical stability constant.
A held-out ID validation set $\mathcal{D}_{\mathrm{val}}$ is used to standardize the two branch scores. For branch $b\in\{\mathrm{sem},\mathrm{rsp}\}$, the standardized score is
\begin{equation}
    \widetilde{s}_b
    =
    \frac{
    s_b-\mu_b^{\mathrm{val}}
    }{
    \sigma_b^{\mathrm{val}}
    +
    \delta_{\mathrm{std}}
    },
\label{eq:branch_standardization}
\end{equation}
where $\mu_b^{\mathrm{val}}$ and $\sigma_b^{\mathrm{val}}$ are the mean and standard deviation of branch $b$ on $\mathcal{D}_{\mathrm{val}}$.
The final OOD score is
\begin{equation}
\begin{aligned}
    S_{\mathrm{ood}}
    \left(
    \mathcal{G}_{*}
    \right)
    =
    \lambda_{\mathrm{ood}}
    \widetilde{s}_{\mathrm{sem}}
    \left(
    \mathcal{G}_{*}
    \right)
    +
    (1-\lambda_{\mathrm{ood}})
    \widetilde{s}_{\mathrm{rsp}}
    \left(
    \mathcal{G}_{*}
    \right),
\end{aligned}
\label{eq:ood_fusion}
\end{equation}
where $\lambda_{\mathrm{ood}}\in[0,1]$ is the branch-balancing coefficient.

\begin{table*}[htbp]
  \centering

  \resizebox{\linewidth}{!}{
    \begin{tabular}{l|cccccccccc|cc}
      \hline
      \multirow{2}{*}{\textbf{Method}} & \textbf{BZR} & \textbf{PTC-MR} & \textbf{AIDS} & \textbf{ENZYMES} & \textbf{IMDB-M} & \textbf{Tox21} & \textbf{FreeSolv} & \textbf{BBBP} & \textbf{ClinTox} & \textbf{Esol} & \multirow{2}{*}{\textbf{A.A.}} & \multirow{2}{*}{\textbf{A.R.}} \\
      & \textbf{COX2} & \textbf{MUTAG} & \textbf{DHFR} & \textbf{PROTEIN} & \textbf{IMDB-B} & \textbf{SIDER} & \textbf{ToxCast} & \textbf{BACE} & \textbf{LIPO} & \textbf{MUV} & & \\
      \hline
      \rowcolor{gray!20}\multicolumn{13}{c}{\textbf{Non-deep Two-step Methods}} \\
      \hline
      PK-LOF & 42.22$_{\pm 8.39}$ & 51.04$_{\pm 6.04}$ & 50.15$_{\pm 3.29}$ & 50.47$_{\pm 2.87}$ & 48.03$_{\pm 2.53}$ & 51.33$_{\pm 1.81}$ & 49.16$_{\pm 3.70}$ & 53.10$_{\pm 2.07}$ & 50.00$_{\pm 2.17}$ & 50.82$_{\pm 1.48}$ & 49.63 & 14.9 \\
      PK-OCSVM & 42.55$_{\pm 8.26}$ & 49.71$_{\pm 6.58}$ & 50.17$_{\pm 3.30}$ & 50.46$_{\pm 2.78}$ & 48.07$_{\pm 2.41}$ & 51.33$_{\pm 1.81}$ & 48.82$_{\pm 3.29}$ & 53.05$_{\pm 2.10}$ & 50.06$_{\pm 2.19}$ & 51.00$_{\pm 1.33}$ & 49.52 & 14.8 \\
      PK-iF & 51.46$_{\pm 1.62}$ & 54.29$_{\pm 4.33}$ & 51.10$_{\pm 1.43}$ & 51.67$_{\pm 2.69}$ & 50.67$_{\pm 2.47}$ & 49.87$_{\pm 0.82}$ & 52.28$_{\pm 1.87}$ & 51.47$_{\pm 1.33}$ & 50.81$_{\pm 1.10}$ & 50.85$_{\pm 3.51}$ & 51.45 & 13.1 \\
      WL-LOF & 48.99$_{\pm 6.20}$ & 53.31$_{\pm 8.98}$ & 50.77$_{\pm 2.87}$ & 52.66$_{\pm 2.47}$ & 52.28$_{\pm 4.50}$ & 51.92$_{\pm 1.58}$ & 51.47$_{\pm 4.23}$ & 52.80$_{\pm 1.91}$ & 51.29$_{\pm 3.40}$ & 51.26$_{\pm 1.31}$ & 51.68 & 12.3 \\
      WL-OCSVM & 49.16$_{\pm 4.51}$ & 53.31$_{\pm 7.57}$ & 50.98$_{\pm 2.71}$ & 51.77$_{\pm 2.21}$ & 51.38$_{\pm 2.39}$ & 51.08$_{\pm 1.46}$ & 50.38$_{\pm 3.81}$ & 52.85$_{\pm 2.00}$ & 50.77$_{\pm 3.69}$ & 50.97$_{\pm 1.65}$ & 51.26 & 13.0 \\
      WL-iF & 50.24$_{\pm 2.49}$ & 51.43$_{\pm 2.02}$ & 50.10$_{\pm 0.44}$ & 51.17$_{\pm 2.01}$ & 51.07$_{\pm 2.25}$ & 50.25$_{\pm 0.96}$ & 52.60$_{\pm 2.38}$ & 50.78$_{\pm 0.75}$ & 50.41$_{\pm 2.17}$ & 50.61$_{\pm 1.96}$ & 50.87 & 14.3 \\
      \hline
      \rowcolor{gray!20}\multicolumn{13}{c}{\textbf{Deep Two-step Methods}} \\
      InfoGraph-iF & 63.17$_{\pm 9.74}$ & 51.43$_{\pm 5.19}$ & 93.10$_{\pm 1.35}$ & 60.00$_{\pm 1.83}$ & 58.73$_{\pm 1.96}$ & 56.28$_{\pm 0.81}$ & 56.92$_{\pm 1.69}$ & 53.68$_{\pm 2.90}$ & 48.51$_{\pm 1.87}$ & 54.16$_{\pm 5.14}$ & 59.60 & 10.4 \\
      InfoGraph-MD & 86.14$_{\pm 6.77}$ & 50.79$_{\pm 8.49}$ & 69.02$_{\pm 11.67}$ & 55.25$_{\pm 3.51}$ & 81.38$_{\pm 1.14}$ & 59.97$_{\pm 2.06}$ & 58.05$_{\pm 5.46}$ & 70.49$_{\pm 4.63}$ & 48.12$_{\pm 5.72}$ & 77.57$_{\pm 1.69}$ & 65.68 & 9.5 \\
      GraphCL-iF & 60.00$_{\pm 3.81}$ & 50.86$_{\pm 4.30}$ & 92.90$_{\pm 1.21}$ & 61.33$_{\pm 2.27}$ & 59.67$_{\pm 1.65}$ & 56.81$_{\pm 0.97}$ & 55.55$_{\pm 2.71}$ & 59.41$_{\pm 3.58}$ & 47.84$_{\pm 0.92}$ & 62.12$_{\pm 4.01}$ & 60.65 & 10.7 \\
      GraphCL-MD & 83.64$_{\pm 6.00}$ & 73.03$_{\pm 2.38}$ & 93.75$_{\pm 2.13}$ & 52.87$_{\pm 6.11}$ & 79.09$_{\pm 2.73}$ & 58.30$_{\pm 1.52}$ & 60.31$_{\pm 5.24}$ & 75.72$_{\pm 1.54}$ & 51.58$_{\pm 3.64}$ & 78.73$_{\pm 1.40}$ & 70.70 & 7.2 \\
       \hline
      \rowcolor{gray!20}\multicolumn{13}{c}{\textbf{End-to-end Training Methods}} \\
      OCGIN & 76.66$_{\pm 4.17}$ & 80.38$_{\pm 6.84}$ & 86.01$_{\pm 6.59}$ & 57.65$_{\pm 2.96}$ & 67.93$_{\pm 3.86}$ & 46.09$_{\pm 1.66}$ & 59.60$_{\pm 4.78}$ & 61.21$_{\pm 8.12}$ & 49.13$_{\pm 4.13}$ & 54.04$_{\pm 5.50}$ & 63.87 & 10.0 \\
      GLocalKD & 75.75$_{\pm 5.99}$ & 70.63$_{\pm 3.54}$ & 93.67$_{\pm 1.24}$ & 57.18$_{\pm 2.03}$ & 78.25$_{\pm 4.35}$ & 66.28$_{\pm 0.98}$ & 64.82$_{\pm 3.31}$ & 73.15$_{\pm 1.26}$ & 55.71$_{\pm 3.81}$ & 86.83$_{\pm 2.35}$ & 72.23 & 7.2 \\
      GOOD-D & 94.99$_{\pm 2.25}$ & 81.21$_{\pm 2.65}$ & 99.07$_{\pm 0.40}$ & 61.84$_{\pm 1.94}$ & 79.94$_{\pm 1.09}$ & 66.50$_{\pm 1.35}$ & 80.13$_{\pm 3.43}$ & 82.91$_{\pm 2.58}$ & 69.18$_{\pm 3.61}$ & 91.52$_{\pm 0.70}$ & 80.73 & 4.5 \\
      HGOE & 95.00$_{\pm 2.70}$ & 82.06$_{\pm 1.63}$ & 99.28$_{\pm 0.34}$ & 64.44$_{\pm 2.19}$ & 81.74$_{\pm 2.25}$ & 68.24$_{\pm 0.60}$ & \cellcolor[rgb]{0.8,0.9,1.0}\textbf{82.89$_{\pm 2.33}$} & 83.46$_{\pm 1.79}$ & 70.09$_{\pm 1.52}$ & 92.64$_{\pm 2.44}$ & 81.98 & 3.0 \\
      CGOD & 95.47$_{\pm 3.85}$ & 81.42$_{\pm 2.04}$ & 98.17$_{\pm 0.28}$ & 61.52$_{\pm 1.62}$ & 79.02$_{\pm 3.80}$ & 69.10$_{\pm 1.58}$ & 81.72$_{\pm 1.07}$ & 81.75$_{\pm 1.43}$ & 65.13$_{\pm 2.61}$ & 89.68$_{\pm 3.02}$ & 80.30 & 4.6 \\
      CLINIC & \cellcolor[rgb]{0.98,0.88,0.75}96.32$_{\pm 1.16}$ & \cellcolor[rgb]{0.98,0.88,0.75}82.60$_{\pm 2.14}$ & \cellcolor[rgb]{0.98,0.88,0.75}99.42$_{\pm 0.16}$ & \cellcolor[rgb]{0.98,0.88,0.75}64.86$_{\pm 2.48}$ & \cellcolor[rgb]{0.98,0.88,0.75}82.44$_{\pm 1.76}$ & \cellcolor[rgb]{0.98,0.88,0.75}70.69$_{\pm 0.42}$ & 82.00$_{\pm 1.16}$ & \cellcolor[rgb]{0.98,0.88,0.75}84.21$_{\pm 1.07}$ & \cellcolor[rgb]{0.98,0.88,0.75}71.31$_{\pm 2.10}$ & \cellcolor[rgb]{0.98,0.88,0.75}93.11$_{\pm 1.06}$ & \cellcolor[rgb]{0.98,0.88,0.75}82.70 & \cellcolor[rgb]{0.98,0.88,0.75}2.1 \\
    \hline
      \textbf{Ours} & \cellcolor[rgb]{0.8,0.9,1.0}\textbf{97.09$_{\pm 0.75}$} & \cellcolor[rgb]{0.8,0.9,1.0}\textbf{93.12$_{\pm 0.38}$} & \cellcolor[rgb]{0.8,0.9,1.0}\textbf{99.97$_{\pm 0.01}$} & \cellcolor[rgb]{0.8,0.9,1.0}\textbf{66.22$_{\pm 0.86}$} & \cellcolor[rgb]{0.8,0.9,1.0}\textbf{83.91$_{\pm 2.90}$} & \cellcolor[rgb]{0.8,0.9,1.0}\textbf{72.18$_{\pm 3.18}$} & \cellcolor[rgb]{0.98,0.88,0.75}82.74$_{\pm 1.06}$ & \cellcolor[rgb]{0.8,0.9,1.0}\textbf{84.56$_{\pm 1.83}$} & \cellcolor[rgb]{0.8,0.9,1.0}\textbf{83.38$_{\pm 1.60}$} & \cellcolor[rgb]{0.8,0.9,1.0}\textbf{93.80$_{\pm 0.65}$} & \cellcolor[rgb]{0.8,0.9,1.0}\textbf{85.70} & \cellcolor[rgb]{0.8,0.9,1.0}\textbf{1.1} \\
      \hline
    \end{tabular}
  }
    \vspace{-5pt}
    \caption{Performance of OOD detection (AUC\%, mean$\pm$std) on ten ID/OOD dataset pairs. A.A.\ and A.R.\ denote the average AUC and average rank across pairs. The best and second-best results are highlighted in light blue and brown yellow, respectively.}
    \vspace{-10pt}
  \label{tab:big_table_results}
\end{table*}

\section{Experiment}
\subsection{Experimental Settings}
\noindent\textbf{Datasets.}
We evaluate OOD detection on 10 dataset pairs derived from two widely adopted graph benchmarks, TUDataset~\cite{morris2020tudataset} and OGB~\cite{hu2020open}.
As in GOOD-D~\cite{liu2023good}, we adopt one dataset as the in-distribution set. We split its samples into a 90\% training subset and a 10\% held-out subset, which is then paired with an equal-sized sample from the shifted dataset to form the evaluation set. We also run anomaly-detection experiments. In these experiments, we label samples belonging to the minority class or the ground-truth anomalous class as anomalous and all others as normal.

\noindent\textbf{Baselines.}
Our comparative evaluation covers 16 baselines, of which 6 rely on graph kernels~\cite{shervashidze2011weisfeiler,neumann2016propagation,breunig2000lof}, 4 adopt a two-step deep learning framework~\cite{sun2019infograph,you2020graph,wu2026gem}, and 6 follow an end-to-end learning paradigm~\cite{zhao2023using,ma2022deep,liu2023good,junwei2024hgoe,wang2026clinic}.

\noindent\textbf{Evaluation and Implementation.}
Following standard practice in OOD detection, we quantify performance using the area under the receiver operating characteristic curve (AUC). A higher score indicates better detection performance. We aggregate the results of five runs and report their mean and standard deviation.

\subsection{Performance on OOD and Anomaly Detection}
We evaluate \method{} on graph OOD detection and anomaly detection, with the results reported in Tables~\ref{tab:big_table_results} and~\ref{tab:anomaly_detection}, respectively. Several key observations can be drawn from the results.
\begin{itemize}
    \item \textit{Superior performance on graph OOD detection.}
    \method{} achieves the best performance on 9 out of 10 datasets and ranks first overall, with an average rank of 1.1. Its mean AUC reaches 85.70\%, exceeding that of the second-best method, CLINIC, by 3.00 percentage points. In particular, \method{} outperforms the strongest baselines by more than 10 percentage points on PTC-MR/MUTAG and ClinTox/LIPO, demonstrating its robustness to substantial shifts in both graph structure and semantics.
    \item \textit{Strong generalization to graph anomaly detection.}
    We evaluate \method{} on 14 graph anomaly detection benchmarks. It achieves the best performance on 12 datasets and obtains an average rank of 1.29. Notably, \method{} surpasses CLINIC by 13.5 and 11.7 percentage points on HSE and COX2, respectively, showing that the proposed latent diffusion and variational perturbation modules can effectively capture subtle anomalous patterns.

    \item \textit{Relatively modest gains on structurally complex graphs.}
    The improvements are less pronounced on social network datasets such as IMDB-M and IMDB-B, as well as on NCI1. A possible reason is that their high edge density or structural diversity introduces substantial redundant information, which may obscure anomalous signals and hinder the diffusion and variational perturbation modules from capturing discriminative structural patterns.
\end{itemize}

\begin{table*}[htbp]
\centering
\rowcolors{1}{rowgray}{white}  %
\resizebox{\linewidth}{!}{%
\begin{tabular}{l|cccccccccccc}
\hline
\rowcolor{headgray}
\textbf{Dataset} & \textbf{PK-OCSVM} & \textbf{PK-iF} & \textbf{WL-OCSVM} & \textbf{WL-iF} & \textbf{InfoGraph-iF} & \textbf{GraphCL-iF} & \textbf{OCGIN} & \textbf{GLocalKD} & \textbf{GOOD-D} & \textbf{HGOE} & \textbf{CLINIC} & \textbf{Ours} \\
\hline
PROTEINS-full & 50.49$_{\pm 4.92}$ & 60.70$_{\pm 2.55}$ & 51.35$_{\pm 4.35}$ & 61.36$_{\pm 2.54}$ & 57.47$_{\pm 3.03}$ & 60.18$_{\pm 2.53}$ & 70.89$_{\pm 2.44}$ & 77.30$_{\pm 5.15}$ & 71.97$_{\pm 3.86}$ & 73.13$_{\pm 0.46}$ & \underline{77.82$_{\pm 3.50}$} & \textbf{78.45$_{\pm 2.56}$} \\
ENZYMES & 53.67$_{\pm 2.66}$ & 51.30$_{\pm 2.01}$ & 55.24$_{\pm 2.66}$ & 51.60$_{\pm 3.81}$ & 53.80$_{\pm 4.50}$ & 53.60$_{\pm 4.88}$ & 58.75$_{\pm 5.98}$ & 61.39$_{\pm 8.81}$ & 63.90$_{\pm 3.69}$ & 67.28$_{\pm 0.99}$ & \underline{68.08$_{\pm 5.78}$} & \textbf{71.22$_{\pm 0.25}$} \\
AIDS & 50.79$_{\pm 4.30}$ & 51.84$_{\pm 2.87}$ & 50.12$_{\pm 3.43}$ & 61.13$_{\pm 0.71}$ & 70.19$_{\pm 5.03}$ & 79.72$_{\pm 3.98}$ & 78.16$_{\pm 3.05}$ & 93.27$_{\pm 4.19}$ & 97.28$_{\pm 0.69}$ & 97.84$_{\pm 0.55}$ & \underline{98.56$_{\pm 0.49}$} & \textbf{98.83$_{\pm 1.07}$} \\
DHFR & 47.91$_{\pm 3.76}$ & 52.11$_{\pm 3.96}$ & 50.24$_{\pm 3.13}$ & 50.29$_{\pm 2.77}$ & 52.68$_{\pm 3.21}$ & 51.10$_{\pm 2.35}$ & 49.23$_{\pm 3.05}$ & 56.71$_{\pm 3.57}$ & 62.67$_{\pm 3.11}$ & 64.39$_{\pm 0.68}$ & \underline{65.95$_{\pm 4.20}$} & \textbf{70.23$_{\pm 9.72}$} \\
BZR & 46.85$_{\pm 5.31}$ & 55.32$_{\pm 6.18}$ & 50.56$_{\pm 5.87}$ & 52.46$_{\pm 3.30}$ & 63.31$_{\pm 8.52}$ & 60.24$_{\pm 5.37}$ & 65.91$_{\pm 1.47}$ & 69.42$_{\pm 7.78}$ & 75.16$_{\pm 5.15}$ & \underline{80.54$_{\pm 1.35}$} & 77.02$_{\pm 6.22}$ & \textbf{84.54$_{\pm 13.45}$} \\
COX2 & 50.27$_{\pm 7.91}$ & 50.05$_{\pm 2.06}$ & 49.86$_{\pm 7.43}$ & 50.27$_{\pm 0.34}$ & 53.36$_{\pm 8.86}$ & 52.01$_{\pm 3.17}$ & 53.58$_{\pm 5.05}$ & 59.37$_{\pm 12.67}$ & 62.65$_{\pm 8.14}$ & \underline{69.52$_{\pm 2.68}$} & 65.70$_{\pm 5.05}$ & \textbf{77.41$_{\pm 13.12}$} \\
DD & 48.30$_{\pm 3.98}$ & 71.32$_{\pm 2.41}$ & 47.99$_{\pm 4.09}$ & 70.31$_{\pm 1.09}$ & 55.80$_{\pm 1.77}$ & 59.32$_{\pm 3.92}$ & 72.27$_{\pm 1.83}$ & 80.12$_{\pm 5.24}$ & 73.25$_{\pm 3.19}$ & 76.95$_{\pm 2.24}$ & \underline{81.91$_{\pm 2.81}$} & \textbf{84.78$_{\pm 0.97}$} \\
NCI1 & 49.90$_{\pm 1.18}$ & 50.58$_{\pm 1.38}$ & 50.63$_{\pm 1.22}$ & 50.74$_{\pm 1.70}$ & 50.10$_{\pm 0.87}$ & 49.88$_{\pm 0.53}$ & \textbf{71.98$_{\pm 1.21}$} & \underline{68.48$_{\pm 2.39}$} & 61.12$_{\pm 2.21}$ & 65.82$_{\pm 1.43}$ & 67.06$_{\pm 1.94}$ & 67.76$_{\pm 3.90}$ \\
IMDB-B & 50.75$_{\pm 3.10}$ & 50.80$_{\pm 3.17}$ & 54.08$_{\pm 5.19}$ & 50.20$_{\pm 0.40}$ & 56.50$_{\pm 3.58}$ & 56.50$_{\pm 4.90}$ & 60.19$_{\pm 8.90}$ & 52.09$_{\pm 3.41}$ & 65.88$_{\pm 0.75}$ & \underline{69.82$_{\pm 1.37}$} & \textbf{73.14$_{\pm 4.07}$} & 69.35$_{\pm 5.50}$ \\
REDDIT-B & 45.68$_{\pm 2.24}$ & 46.72$_{\pm 3.42}$ & 49.31$_{\pm 2.33}$ & 48.26$_{\pm 0.32}$ & 68.50$_{\pm 5.56}$ & 71.80$_{\pm 4.38}$ & 75.93$_{\pm 8.65}$ & 77.85$_{\pm 2.62}$ & 88.67$_{\pm 1.24}$ & 89.41$_{\pm 1.21}$ & \underline{89.92$_{\pm 1.25}$} & \textbf{90.67$_{\pm 0.70}$} \\
HSE & 57.02$_{\pm 8.42}$ & 56.87$_{\pm 10.51}$ & 62.72$_{\pm 10.13}$ & 53.02$_{\pm 5.12}$ & 53.56$_{\pm 3.98}$ & 51.18$_{\pm 2.71}$ & 64.84$_{\pm 4.70}$ & 59.48$_{\pm 1.44}$ & 69.65$_{\pm 2.14}$ & \underline{74.50$_{\pm 3.73}$} & 66.50$_{\pm 1.21}$ & \textbf{79.98$_{\pm 4.75}$} \\
MMP & 46.65$_{\pm 6.31}$ & 50.06$_{\pm 3.73}$ & 55.24$_{\pm 3.26}$ & 52.68$_{\pm 3.34}$ & 54.59$_{\pm 2.01}$ & 54.54$_{\pm 1.86}$ & 71.23$_{\pm 0.16}$ & 67.84$_{\pm 0.59}$ & 70.51$_{\pm 1.56}$ & \underline{71.94$_{\pm 0.54}$} & 70.27$_{\pm 1.30}$ & \textbf{73.64$_{\pm 7.01}$} \\
p53 & 46.74$_{\pm 4.88}$ & 50.69$_{\pm 2.02}$ & 54.59$_{\pm 4.46}$ & 50.85$_{\pm 2.16}$ & 52.66$_{\pm 1.95}$ & 53.29$_{\pm 2.32}$ & 58.50$_{\pm 0.37}$ & 64.20$_{\pm 0.81}$ & 62.99$_{\pm 1.55}$ & 64.70$_{\pm 1.16}$ & \underline{66.41$_{\pm 0.35}$} & \textbf{67.61$_{\pm 3.81}$} \\
PPAR-gamma & 53.94$_{\pm 6.94}$ & 45.51$_{\pm 2.58}$ & 57.91$_{\pm 6.13}$ & 49.60$_{\pm 0.22}$ & 51.40$_{\pm 2.53}$ & 50.30$_{\pm 1.56}$ & 71.19$_{\pm 4.28}$ & 64.59$_{\pm 0.67}$ & 67.34$_{\pm 1.71}$ & 71.92$_{\pm 4.17}$ & \underline{72.10$_{\pm 0.91}$} & \textbf{73.40$_{\pm 5.30}$} \\
\hline
\rowcolor{headgray}
\textbf{Avg. Rank} & 10.71 & 9.79 & 9.07 & 9.57 & 8.29 & 8.71 & 5.57 & 5.00 & 4.36 & 2.93 & 2.57 & \textbf{1.29} \\
\hline
\end{tabular}%
}
\vspace{-8pt}
\caption{Anomaly detection performance in terms of AUC (\%) with best in bold and second-best underlined. Results are reported as mean $\pm$ standard deviation.}
\label{tab:anomaly_detection}
\end{table*}

\subsection{Ablation Study}
VIOLIN is optimized with three complementary components: multi-scale consistency, semantic prototype learning, and variational perturbation.
To assess the individual contribution of each component, we perform ablation experiments by sequentially removing one component at a time, as reported in Table~\ref{tab:ablation_study}. Several observations can be drawn.
\begin{itemize}
    \item Removing either multi-scale consistency or semantic prototypes consistently degrades performance, demonstrating their complementary roles in conditioned latent diffusion. The former preserves local and higher-order structural semantics during latent reconstruction, while the latter diverse class-specific ID regions using original and augmented diffusion representations.
    \item Variational perturbation delivers the largest overall performance gain among the three components. Its perturbation responses capture prediction instability beyond semantic distance, thereby helping identify challenging OOD graphs located near ID prototypes.
    \item The full model achieves the best overall results, indicating that conditioned latent diffusion and VMP address complementary failure modes. Structural and semantic modeling improves ID coverage, while perturbation-based uncertainty enhances OOD discrimination.
\end{itemize}

\begin{table}[t]
  \centering
    \vspace{-13pt}
  \resizebox{\linewidth}{!}{
    \begin{tabular}{c|ccccc}
      \hline
      \multirow{2}{*}{\textbf{Variant}} & \textbf{BZR} & \textbf{PTC-MR} & \textbf{AIDS} & \textbf{ENZYMES} & \textbf{FreeSolv} \\
                                        & \textbf{COX2} & \textbf{MUTAG}   & \textbf{DHFR} & \textbf{PROTEIN} & \textbf{ToxCast} \\
      \hline
      w/o Semantic Prototypes        & 92.32$_{\pm 3.73}$ & \cellcolor[rgb]{0.98,0.88,0.75}91.32$_{\pm 0.47}$ & \cellcolor[rgb]{0.98,0.88,0.75}83.30$_{\pm 10.38}$ & \cellcolor[rgb]{0.98,0.88,0.75}64.00$_{\pm 1.91}$ & 59.31$_{\pm 7.67}$ \\
      w/o Variational Perturbation   & 88.12$_{\pm 2.63}$ & 59.43$_{\pm 10.32}$ & 56.15$_{\pm 16.39}$ & 59.68$_{\pm 5.63}$ & \cellcolor[rgb]{0.98,0.88,0.75}67.79$_{\pm 8.92}$ \\
      w/o Multi-scale Consistency    & \cellcolor[rgb]{0.98,0.88,0.75}95.24$_{\pm 2.74}$ & 78.59$_{\pm 4.20}$ & 55.64$_{\pm 15.39}$ & 56.69$_{\pm 5.20}$ & 64.08$_{\pm 8.11}$ \\
      Full Model                     & \cellcolor[rgb]{0.8,0.9,1.0}\textbf{97.09$_{\pm 0.75}$} & \cellcolor[rgb]{0.8,0.9,1.0}\textbf{93.12$_{\pm 0.38}$} & \cellcolor[rgb]{0.8,0.9,1.0}\textbf{99.97$_{\pm 0.01}$} & \cellcolor[rgb]{0.8,0.9,1.0}\textbf{66.22$_{\pm 0.86}$} & \cellcolor[rgb]{0.8,0.9,1.0}\textbf{82.74$_{\pm 1.06}$} \\
      \hline
    \end{tabular}
  }
    \vspace{-8pt}
    \caption{Ablation study of \method{} in terms of AUC (\%, mean $\pm$ std).}
  \label{tab:ablation_study}
\end{table}

\begin{figure}[t]
    \centering
    \includegraphics[width=\linewidth]{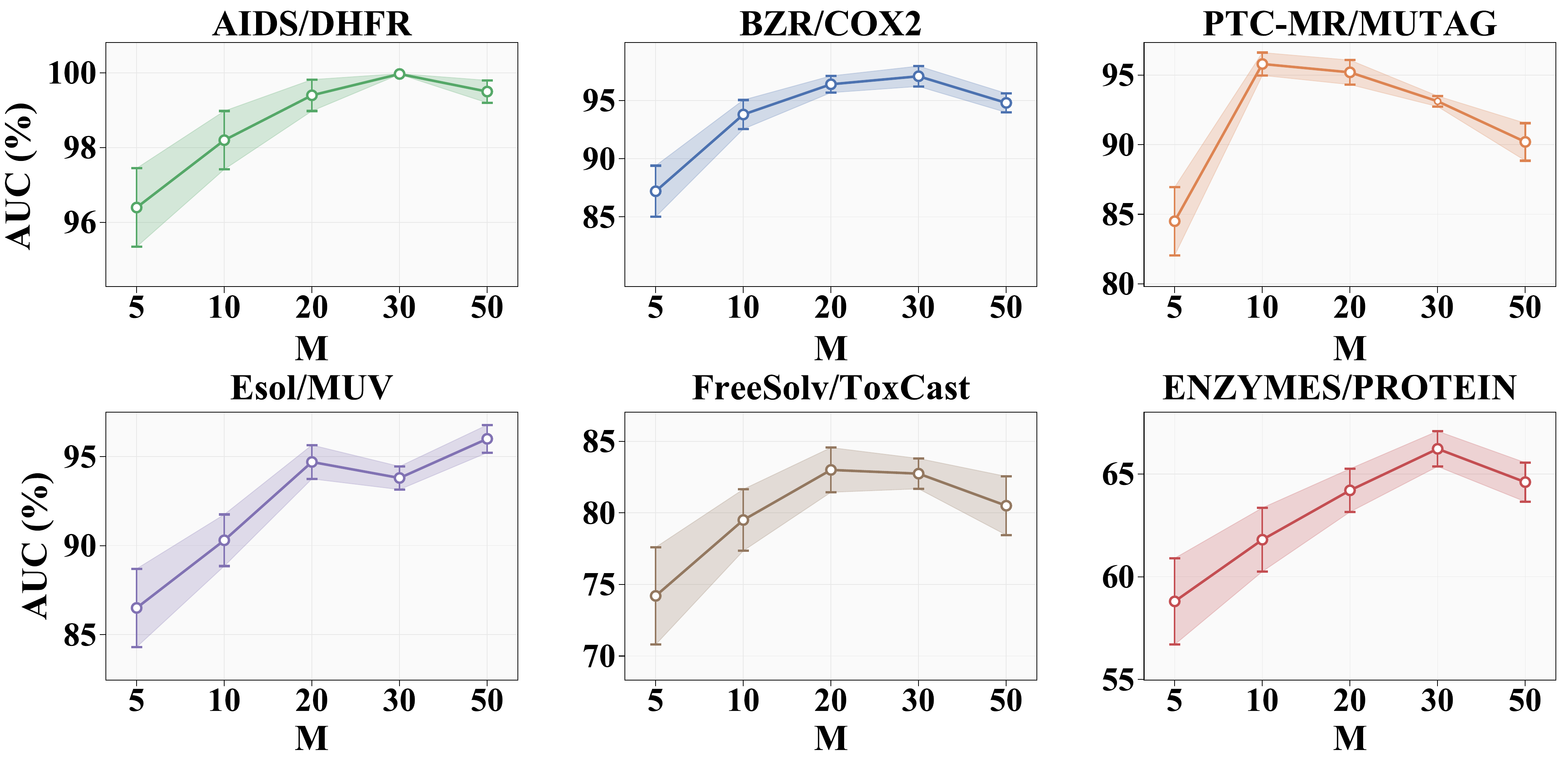}
    \vspace{-15pt}
    \caption{Sensitivity analysis of the number of the hyperparameter \(M\) on six representative datasets.}
    \vspace{-15pt}
    \label{fig:sensitivity_M}
\end{figure}
\begin{figure}[t]
    \centering
    \includegraphics[width=\linewidth]{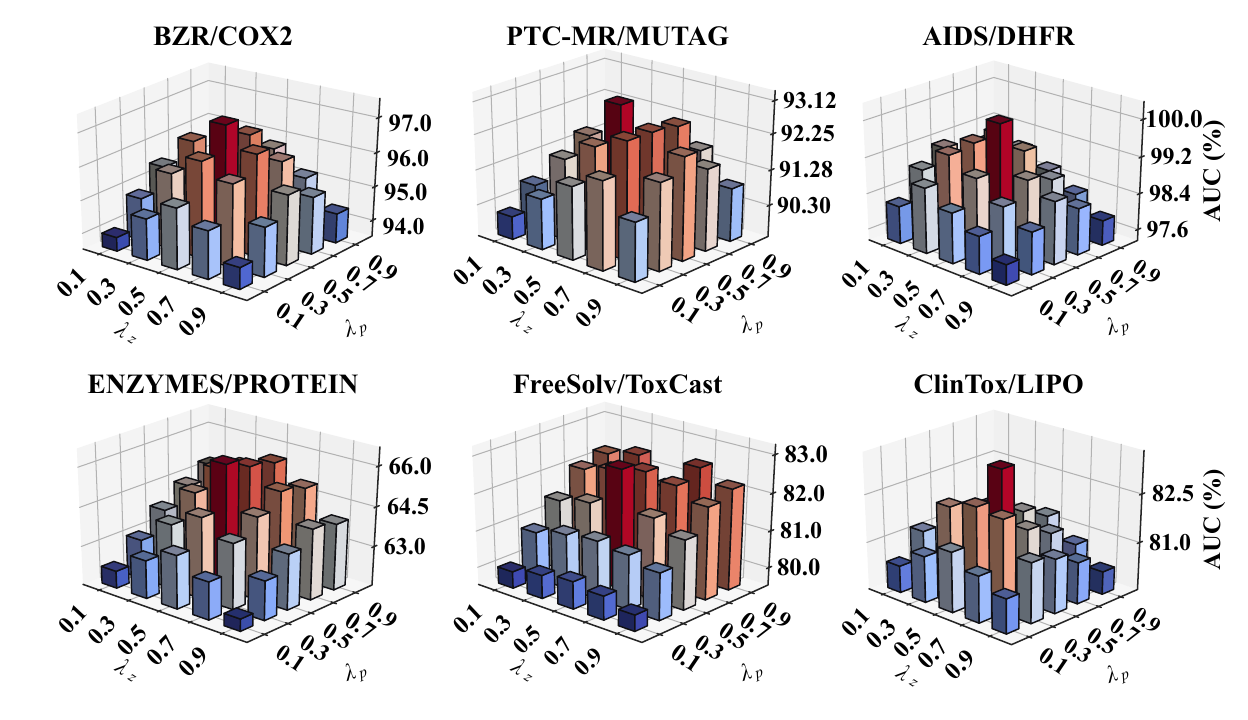}
    \vspace{-11pt}
    \caption{Sensitivity analysis of the number of the hyperparameter $\lambda_z$ and $\lambda_p$ on six representative datasets.}
    \label{fig:sensitivity_3d}
    \vspace{-10pt}
\end{figure}

\begin{figure}[t]
    \centering
    \vspace{-15pt}
    \includegraphics[width=\linewidth]{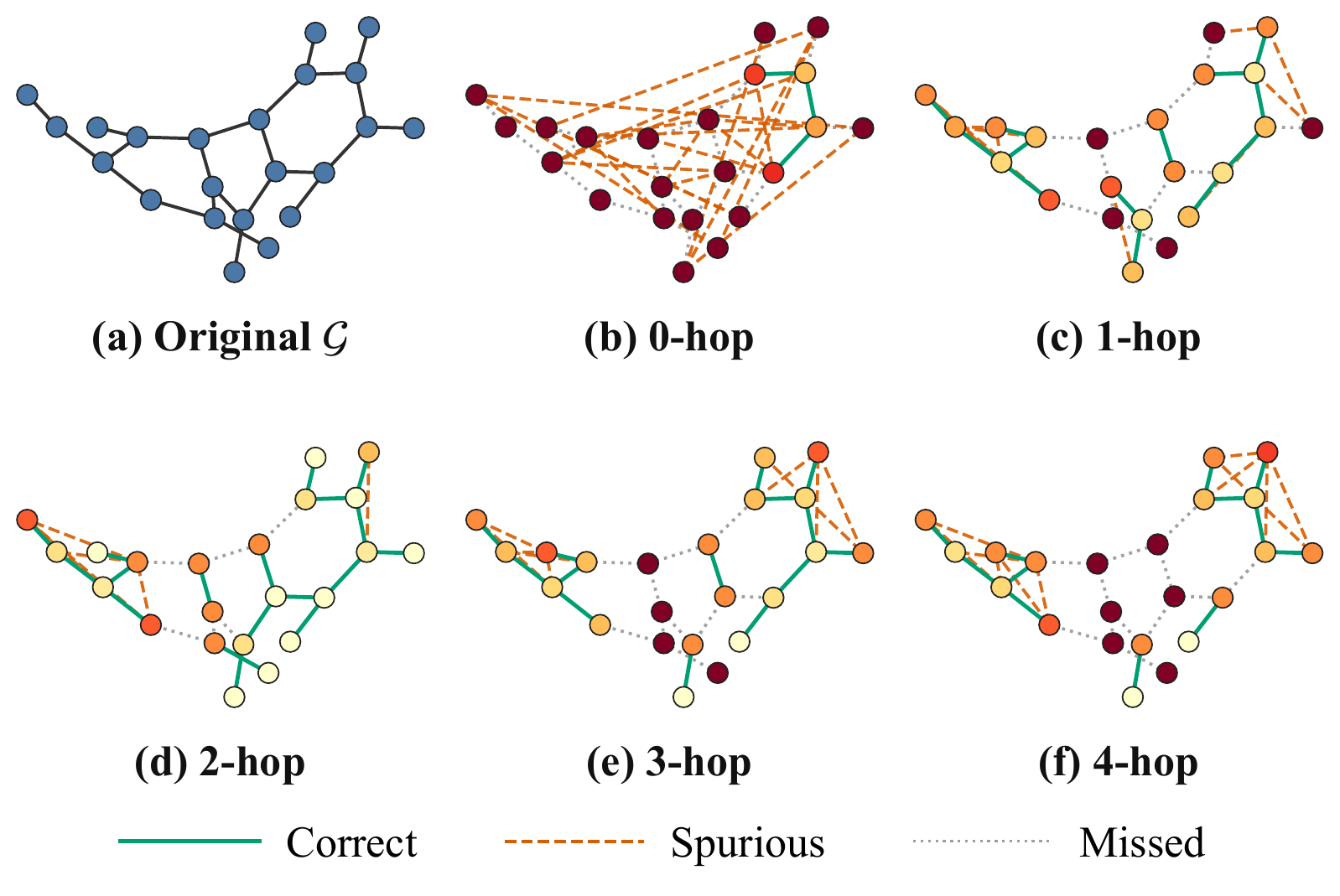}
    \vspace{-18pt}
    \caption{Visualization of multi-hop neighborhood-conditioned latent diffusion. Warmer color intensity indicates higher error density (spurious or missed bonds). }
    \label{fig:Visuliazation}
    \vspace{-10pt}
\end{figure}

\subsection{Hyperparameter Analysis}

\noindent\textbf{Sensitivity Analysis of $M$.}
To investigate the sensitivity of the number of sampled head perturbations $M$, we vary $M\in\{5,10,20,30,50\}$ and report ROC-AUC on six ID/OOD pairs in Figure~\ref{fig:sensitivity_M}. We can observe that, performance consistently improves as $M$ grows from small to moderate, with additional gains on some datasets up to a larger scale. Yet setting it too high slightly degrades results on several pairs, likely due to redundancy. While the best count varies by dataset, moderate choices are near‑optimal for most cases. We thus adopt $M=30$ in our main experiments.

\noindent\textbf{Sensitivity Analysis of $\lambda_p$ and $\lambda_z$.}
To investigate the sensitivity of $\lambda_p$ and $\lambda_z$, we vary $\lambda_p,\lambda_z\in\{0.1,0.3,0.5,0.7,0.9\}$ and report AUROC on six ID/OOD pairs in Figure~\ref{fig:sensitivity_3d}. Results demonstrated that, the performance remains competitive when both coefficients lie in a moderate mid-range across datasets, while extreme values lead to clear degradation. Specifically, overly small coefficients weaken the corresponding constraint and hurt OOD separability, whereas overly large coefficients over-perturb the prediction head and likewise impair detection. We therefore adopt $\lambda_p=\lambda_z=0.5$ as the default setting in our main experiments.

\subsection{Visualization}
To examine the effect of neighborhood-order structural conditioning on latent reconstruction, we visualize the resulting recovered molecular topologies under different~$k$ in Fig.~\ref{fig:Visuliazation}. At $k{=}0$, reconstruction contains many spurious edges and large local topology errors, showing that denoising without structural context cannot preserve the molecular skeleton. Increasing $k$ to~$1$ and then~$2$ progressively restores correct bonds while reducing missed and spurious edges, with $k{=}2$ yielding the best overall quality. However, expanding the neighborhood to~$k{=}3,4$ introduces mild degradation and more missed bonds, consistent with oversmoothing from excessive aggregation. These results support moderate multi-hop structural conditioning for preserving topological fidelity during robust ID semantic learning in the diffusion branch.

\section{Conclusion}
This paper presents \method{}, a graph OOD detection framework that models semantic variation and prediction stability.
Guided by multi-hop structural information, latent diffusion enriches plausible ID representations, while supervised contrastive learning organizes them into discriminative semantic regions.
Lightweight variational perturbations are further introduced into the prediction heads to assess the stability of ID responses under parameter changes.
By combining semantic and perturbation response deviations, \method{} provides complementary evidence for separating ID and OOD graphs.
Extensive experiments on real-world benchmark datasets demonstrate that \method{} consistently outperforms existing state-of-the-art methods, confirming its effectiveness and robustness across diverse graph distribution shifts.

\section{Acknowledgements}
Qi Zhang is supported by the National Natural Science Foundation of China under Grant 62106047 and the Scientific Research Laboratory of AI Technology and Applications, University of International Business and Economics. Yifan Wang is supported by the Fundamental Research Funds for the Central Universities in UIBE (Grant No. 23QN02), the Humanities and Social Sciences Research Fund of the Ministry of Education of China under Grant 25YJCZH275 and Open Research Fund of The State Key Laboratory of Multimodal Artificial Intelligence Systems.

\bibliography{aaai2027}

\end{document}